\documentclass[letterpaper]{article} 
\usepackage[preprint]{aaai2027}  
\copyrighttext{Accepted at the AAAI 2027 Workshop on Geometric \& Spatial Reasoning in Vision-Language Models (GSR-VLM).}
\usepackage[hyphens]{url}  
\usepackage{graphicx} 
\usepackage{natbib}  
\usepackage{caption} 
\usepackage{algorithm}
\usepackage{algorithmic}

\usepackage{newfloat}
\usepackage{listings}
\DeclareCaptionStyle{ruled}{labelfont=normalfont,labelsep=colon,strut=off} 
\floatstyle{ruled}
\newfloat{listing}{tb}{lst}{}
\floatname{listing}{Listing}

\usepackage{booktabs}
\usepackage{amsmath}
\usepackage{amssymb}
\usepackage{bm}

\pdftrailerid{}

\title{\textsc{SkipBand}: Training VLMs on Questions That Are Hard, but Not Too Hard}
\author{
    Shahrzad Esmat\textsuperscript{\rm 1},
    Sriram Chakaravarthy\textsuperscript{\rm 2},
    Kiran Byadarhaly\textsuperscript{\rm 2},
    Ali Jannesari\textsuperscript{\rm 3},
    Harish Kashyap\textsuperscript{\rm 1}
}
\affiliations{
    \textsuperscript{\rm 1}Pandita AI Inc., United States\\
    \textsuperscript{\rm 2}Pandita AI Inc., India\\
    \textsuperscript{\rm 3}Iowa State University, United States
}

\begin{document}

\maketitle

\begin{abstract}
Vision-language models show an impressive ability to interpret images and text together, and reinforcement learning with verifiable rewards strengthens it on tasks whose answers can be checked. In group-relative methods such as group relative policy optimization (GRPO), a model learns most from a question when its answers to it are mixed, some right and some wrong, so which questions enter training matters. Selectors that estimate each question's difficulty from sampled responses must generate responses to the whole pool before training begins, which in our setting costs a fifth as many generated responses as the training run itself. UFO-RL avoids this cost by ranking questions in one forward pass, by the model's confidence in the correct answer, and it trains on the questions nearest the pool's mean confidence, based on the assumption that questions of intermediate difficulty are the most useful. We apply this score to visual multiple-choice questions but train on a different part of the ranking. UFO-RL trains on the middle of the ranking, whereas \textsc{SkipBand} skips the questions the model is least confident on and trains on the band of questions that comes next, questions that are hard for the model but not the hardest. The training algorithm, GRPO, is unchanged. We train Qwen3-VL-8B-Instruct on 1,000 of 3,023 perception questions about DOCCI photographs, with the same number of training steps for every selection, and test it on held-out DOCCI questions and on 691 held-out geometry problems that never enter training. On DOCCI, where the untrained model scores 38\%, \textsc{SkipBand} skips the 500 questions the model is least confident on and reaches a mean accuracy of 49.9\% across three runs, against 47.4\% for random selection and 48.8\% for the 1,000 questions the model is least confident on. In a single run it is 2.82 points above a band of the same size around the pool mean, as in UFO-RL. On geometry it reaches 84.5\%, against 83.2\% for random selection, and it has the highest mean accuracy among the selections of the same size on both holdouts. Applied to a pool of 5,808 geometry questions, the same rule scores 0.98 points above random selection.
\end{abstract}

\section{Introduction}
\label{sec:introduction}

Vision-language models have shown an impressive ability to interpret text and images together, and reinforcement learning with verifiable rewards (RLVR) strengthens that ability on tasks where the answer is checkable, such as visual multiple-choice questions \citep{qwen2025vl,wu2026seeing,gao2026diva}. In group-relative approaches such as group relative policy optimization (GRPO), the model generates multiple responses for each question, a verifier then evaluates whether each one is correct, and the model learns from the differences between these outcomes \citep{shao2024deepseekmath}. Questions the model always gets right, and questions it always gets wrong, provide none of the differences these methods need. The questions chosen for training therefore influence what the model learns. This has led to choosing questions based on the model's estimated success rate instead of weighting all questions equally \citep{foster2025frontier,zhou2026insight}. Those estimates come from the model's own answers, generated before training for the whole pool, the set of candidate questions, or collected while training runs. A selection method must therefore justify both the subset it picks and the effort needed to pick it.

Existing methods handle this trade-off in different ways. Some selectors, which we call outcome-based, sample responses for the whole pool before training and infer difficulty from whether each response is correct, and that sampling is itself the main cost. Reward-history selectors draw on the outcomes of a previous training run, so one must already exist. Online methods such as GRESO use reward dynamics to forecast which questions will be uninformative and skip them before their answers are generated \citep{zheng2025greso}, so they alter the training procedure rather than the training set. Likelihood-based selection replaces outcomes with the model's own probabilities and avoids generation altogether. UFO-RL \citep{zhao2025uforl} is the closest such method. Its released implementation scores each question by the model's average log-probability of the reference answer in a single forward pass, which its paper reports to be up to 185 times faster than a sixteen-sample estimate, and it keeps the tenth of the pool whose confidence lies nearest the pool mean. For a multiple-choice question answered by a single letter, this score reduces to the likelihood of the correct option letter, and we use it too.

What UFO-RL leaves open is where along the likelihood ranking to take the training questions. It keeps a band, a slice of consecutive questions, from the middle, following an idea from education that learners gain most from tasks of medium difficulty. Its own study of where models learn most trains on each tenth of a ranking by sampled accuracy, which requires generating answers, and for several of its models the best tenth lies on the harder side of the middle. On the likelihood ranking it compares the middle with only a few other tenths, none between the hardest tenth and the middle. Moderate Coreset, which also keeps examples near the median of its score, notes that the best interval changes from one setting to another \citep{xia2023moderate}. It therefore remains unclear which part of a likelihood ranking to train on.

We study this question on visual multiple-choice questions. Our selector, \textsc{SkipBand}, uses the same single-pass score and keeps a different part of its ranking. It skips the lowest-scoring questions, those on which the model is least confident, and keeps the next band, so the kept questions are hard for the model but not the hardest. Applying the rule takes one forward pass per question and no generated answers, and training proceeds with unchanged GRPO.

We train on perception questions and test on geometry. The training pool holds 3,023 of the 3,360 visual questions that \citet{wu2026seeing} built from DOCCI photographs \citep{onoe2024docci}. We evaluate on the other 337, the DOCCI holdout, and on a separate set of 691 geometry problems over Geo170K diagrams \citep{gao2023gllava}, the geometry holdout. Geometry is an evaluation set in this main study and not a training
pool, so it shows what training on perception questions changes on geometric problems.
We train Qwen3-VL-8B-Instruct \citep{qwen2025vl} with the same number of training steps for every selection.

\textsc{SkipBand} has the highest mean accuracy among the selections of the same size on both holdouts, 2.54 points above random on DOCCI and 1.35 on the geometry holdout. Geometry answers are long, and under the 2,048-token evaluation limit the untrained model leaves 16.5\% of them without a final answer. Training lowers that share for every selection, the most for \textsc{SkipBand}, and geometry accuracy follows it closely (Section~\ref{sec:results}). On a pool of geometry questions, where the ranking has no too-hard tail, the rule scores 0.98 points above random selection and within half a point of the other bands (Section~\ref{sec:geometry-pool}).

Our contributions are as follows.

\begin{itemize}
    \item \textbf{A selection rule that skips the lowest-scoring questions.} \textsc{SkipBand} ranks the pool by a single-pass likelihood score, skips the lowest-scoring questions, and keeps the next band. Applying the rule takes one forward pass per question and no generated answers, and GRPO is left unchanged (Section~\ref{sec:method}).
    \item \textbf{A comparison of band placements under one score.} With the score and the subset size held fixed, our band is 1.08 points above the lowest-scoring band on DOCCI over three runs, and 2.82 points above UFO-RL's mean-centered band in a single run (Section~\ref{sec:placement}).
    \item \textbf{A comparison with selectors that sample responses.} At equal subset size and training steps, \textsc{SkipBand} has the highest mean accuracy among the 1,000-question selections on both holdouts, above four outcome-based selectors, which sample responses for the whole pool before training (Section~\ref{sec:results}).
    \item \textbf{Geometry as a holdout and as a second pool.} We report the share of unfinished answers alongside accuracy on a geometry holdout that never enters training, and we apply the rule unchanged to a pool of 5,808 geometry questions (Section~\ref{sec:geometry-pool}).
\end{itemize}

\section{Setup and the Cost of a Ranking}
\label{sec:challenge}

\begin{figure*}[t]
    \centering
    \includegraphics[width=0.74\textwidth]{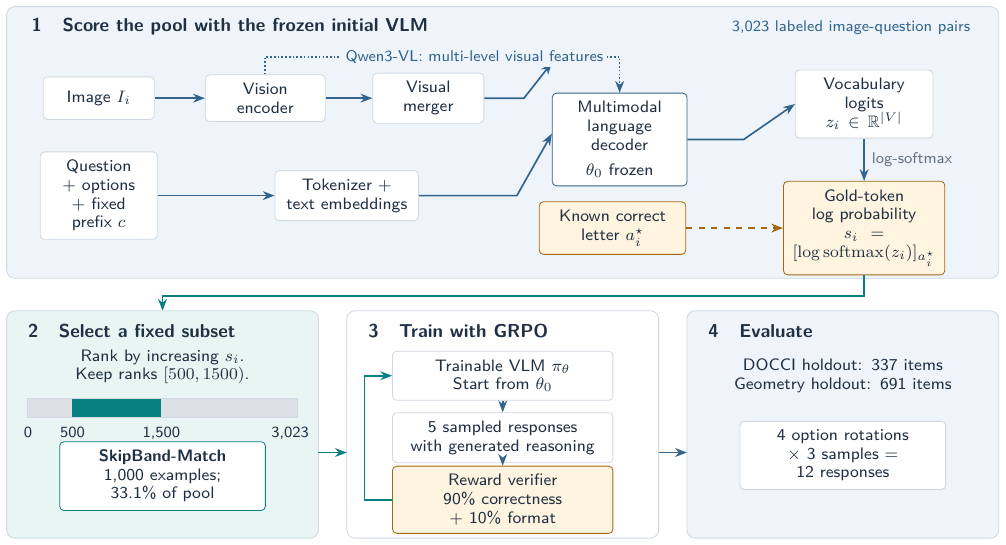}
    \caption{\textsc{SkipBand} selection and training. The initial VLM scores each image and question under a fixed answer prefix. The known label only selects which entry of the model's next-token log-probabilities becomes the score, and is never inserted into the input. A band of the ranking fixes the training subset for GRPO.}
    \label{fig:skipband-overview}
\end{figure*}

\paragraph{Selection as scoring and retention.}
Let $\mathcal{D}=\{(x_i,a_i^\star)\}_{i=1}^{N}$ be a labeled pool, where $x_i=(I_i,q_i)$
contains an image and a question with four answer options, and
$a_i^\star\in\mathcal{A}=\{\mathrm{A},\mathrm{B},\mathrm{C},\mathrm{D}\}$ is the correct
option letter. Given an initial vision-language policy $\pi_{\theta_0}$, the model before any RL training, and a subset
budget $B<N$, our goal is to construct a fixed subset for subsequent RL training. We
separate this into a scoring rule, which scores each candidate, and a retention rule,
which chooses a band of the resulting ranking. The score is computed once, before
optimization, and is used only to choose the subset. The model being trained starts from $\theta_0$, while the copy that computes the scores keeps $\theta_0$ unchanged.
Figure~\ref{fig:skipband-overview} illustrates the pipeline.

\paragraph{Balanced training inputs.}
\label{sec:balanced-keys}
Correct-answer token likelihood can change when the options are reordered, and language models tend to prefer particular option positions \citep{zheng2026pagrpo}. Before scoring or selection we therefore reorder each
training candidate's options so that the gold letter, the correct option letter, is each of the four letters equally often across the pool, and we recompute scores
after balancing; Appendix~\ref{app:pilot} reports a rank correlation between the two option orders. The assignment depends only on a hash of the question text (Appendix~\ref{app:implementation}). Below,
$x_i$ and $a_i^\star$ refer to the balanced inputs and labels.

\paragraph{Group relative policy optimization.}
We call each way of choosing the training questions, together with the models trained on that choice, an \emph{arm}. All static arms, meaning the arms whose training subset is fixed before training begins, use the same GRPO training recipe \citep{shao2024deepseekmath}.
For a selected question, the rollout policy generates $G=5$ responses under the normal
reasoning prompt, without the scoring prefix of Section~\ref{sec:skipband-score}. A response
receives reward 0.9 for a correct extracted answer plus 0.1 for following the required format, and advantages are standardized within each group of five.
Appendix~\ref{app:grpo-objective} states the reward, the advantage and the clipped
objective exactly.

\paragraph{The cost of a ranking.}
\label{sec:selection-cost}
Outcome-based selectors estimate each candidate's difficulty from sampled responses, so
the model must generate many responses to every candidate in the pool before optimization begins. For our pool a probe that samples sixteen responses to every candidate spends 48,368 responses on this. The cost
is paid in full whether or not the resulting ranking helps. A single-pass likelihood score, as in UFO-RL, avoids it. We therefore adopt such a score and ask which part of its ranking to keep and how much accuracy the resulting subset delivers.

\section{\textsc{SkipBand}: Generation-Free Selection with GRPO}
\label{sec:method}

\textsc{SkipBand} scores every candidate with the initial
model's likelihood for the correct answer, retains a band of the resulting
ranking, and trains on that fixed subset with the objective left unchanged. Neither selection step generates a response.

\subsection{Generation-Free Correct-Answer Scoring}
\label{sec:skipband-score}

Let $h(x_i)$ denote the input that the model receives once its chat template has been applied to the image, the question, the options and the instruction to reason. We append the same assistant prefix $c$ to every candidate, stopping immediately before the answer letter. The prefix is a short reasoning block stating that the image has been examined, followed by the opening characters of the answer box (Appendix~\ref{app:implementation} gives the exact text). The gold letter is withheld from the input and used only to index the output distribution.

For vocabulary $V$, let $z_i\in\mathbb{R}^{|V|}$ be the next-token logits at the end of $h(x_i)\mathbin{\Vert}c$, and let $t(a)$ map an option letter to its token identifier. We define
\begin{equation}
\begin{split}
 s_i &\equiv \log\pi_{\theta_0}\!\left(t(a_i^\star)\mid h(x_i)\mathbin{\Vert}c\right) \\
     &= z_{i,t(a_i^\star)}-\log\sum_{v\in V}\exp(z_{i,v}).
\end{split}
\label{eq:skipband-logits}
\end{equation}
A larger score indicates greater probability assigned to the correct letter in this scoring context. We evaluate the model in inference mode, check which token each option letter becomes when it follows the prefix, and compute log-softmax in float32. Each candidate requires one forward pass and no decoding or backward pass. The score and the selected question use the same option order.
The normalization in Equation~\ref{eq:skipband-logits} spans the full vocabulary rather than the option letters alone; Appendix~\ref{app:implementation} decomposes it. The score is a likelihood under a supplied prefix, which can differ from the model's success after reasoning, so we judge it by the accuracy of models trained on the questions it selects. For a single-letter answer it equals, up to the prompt, the answer-token confidence that the released UFO-RL code computes on the reference answer \citep{zhao2025uforl}.

\subsection{Fixed-Band Selection}
\label{sec:window}
Let $\sigma$ be a permutation of the pool indices in increasing order of $s_i$, using image path as a deterministic tie-breaker. With zero-based ranks, offset $L$, and $0\leq L\leq N-B$, retain
\begin{equation}
 \mathcal S_{L,B}=\{(x_{\sigma(j)},a_{\sigma(j)}^\star):L\leq j<L+B\}.
 \label{eq:interval}
\end{equation}
Keeping an interior band of a ranking follows Moderate Coreset \citep{xia2023moderate}, and our rule differs in where the band lies. The name \textsc{SkipBand} describes the rule, which skips the lowest-scoring tail of the ranking and keeps the next band. Our main rule, \textsc{SkipBand-Match} (Match for short), uses $L=500$ and $B=1{,}000$ for $N=3{,}023$, so it removes the 500 lowest-scoring and the 1,523 highest-scoring candidates and keeps approximately the 16.5th to 49.6th percentiles, below the median.

We fixed the offset in a written plan before we built or trained either band, and we chose its value with sixteen-sample probe results for this pool. A question is initially unsuccessful when the initial model answers it correctly in none of its sixteen probe responses, and we call the share of such questions in a subset its coverage. The offset gives the band about the coverage of RIPE, the probe-based control it was to be compared with (Section~\ref{sec:setup}). That share was 49.6\% for the band and 53.4\% for RIPE before answer positions were balanced, and it is 44.3\% and 46.7\% after balancing; the suffix Match refers to this matching, and Appendix~\ref{app:implementation} tabulates coverage against offset. We wrote the plan after exploratory analyses of earlier runs, and it predicted parity with RIPE to within two points. The rule itself reads $s_i$ alone, so applying it to a pool generates no response. The Hard control instead uses $L=0$ with the same score and subset budget, so it skips nothing and keeps the 1,000 lowest-scoring questions. The two bands have ranks $[500,1000)$ in common and differ in the other 500 questions, so a difference between them comes from the band kept and not from the score.

The subset stays fixed throughout each run, and training treats every retained question alike. The objective, reward and optimization recipe are
identical across the static arms of Section~\ref{sec:experiments}; \textsc{SkipBand}
changes only which questions the subset holds.

\section{Experiments}
\label{sec:experiments}

\subsection{Experimental Setup}
\label{sec:setup}
\paragraph{Datasets and splits.}
We use the 3,360 visual multiple-choice questions that \citet{wu2026seeing} built from DOCCI photographs \citep{onoe2024docci}, which ask about the content of the photographs. We take 3,023 as training candidates and 337 as the DOCCI holdout, with distinct images and no overlap between the two, and we refer to results on this holdout as in-distribution results. In the pool as released, the correct answer is B for 48.5\% of the questions and D for 2.6\%, so we balance answer positions once on the full pool before scoring, keeping the option order identical for questions shared across arms. After balancing, the four letters are correct equally often across the pool, to within one question, although not necessarily within a selected subset. The holdout is left as released, since our evaluation, described below, presents each question with its correct answer at each of the four letters in turn. The \emph{geometry holdout} is a separate set of 691 geometry problems drawn from Geo170K \citep{gao2023gllava} via the VisualReasoning set of \citet{wu2026seeing}. No arm of the main study trains on geometry questions, so this holdout shows what training on perception questions changes on geometric problems.

\paragraph{Comparators.}
We compare Match and the Hard control with eight other arms. Six of them share the 1,000-question budget, while full-pool training and GRESO use every candidate. \textbf{Random} draws its subset without replacement and reuses it across runs. \textbf{Full pool} trains on the whole pool with balanced answer positions, and we also report it with the answer positions as released (original key). \textbf{Static InSight} applies the scoring rule of InSight \citep{zhou2026insight} once, to success rates estimated from the probe, and omits the updates that the published method makes to those estimates during training. The \textbf{ZPD-inspired} control \citep{yang2026zpd} treats the negated score as a question's difficulty and ranks questions by their Rasch information, a quantity from item response theory that is largest when a question's difficulty equals the model's estimated ability, and it omits the calibration stage of the published method. \textbf{RIPE} and \textbf{UNRIPE} are controls of our own. Each combines one half of the initially unsuccessful questions, the higher-scoring half for RIPE and the lower-scoring half for UNRIPE, with the same set of other questions, so the two subsets have the same size and the same coverage. The \textbf{ported UFO-RL band} applies the mean-centered retention rule of UFO-RL \citep{zhao2025uforl} to our score and keeps 1,000 questions in place of its tenth of the pool, which places it at ranks $[1083,2083)$. It uses our scoring prompt, and for single-letter answers the score that the released UFO-RL code computes reduces to ours (Appendix~\ref{app:implementation}). \textbf{GRESO} \citep{zheng2025greso} uses the rewards observed earlier in training to skip questions before generating responses to them, on the full pool with the original key. Appendix~\ref{app:implementation} gives the implemented forms.

\paragraph{Training protocol.}
The main study trains Qwen3-VL-8B-Instruct on eight B200 GPUs. Each run takes 176 training steps, and at each step the model generates five responses to each of 256 questions, for a planned total of 225,280 responses. The batch size for model updates is 64, the learning rate is $10^{-6}$, weight decay is $10^{-2}$, and the coefficient of the penalty that keeps the trained model close to a fixed reference model is $0.01$. We train in bfloat16 with both visual and language components unfrozen, and we evaluate the checkpoint at the end of the planned schedule rather than selecting checkpoints by held-out accuracy.
The eight arms in the upper part of Table~\ref{tab:main} have three runs each. The ZPD-inspired, ported UFO-RL and GRESO arms have one run each and are exploratory, and a single-run LIMR-inspired comparison is reported in Appendix~\ref{app:limr}. All static arms have the same number of training steps and generated responses, so a 1,000-question subset is revisited about three times as often per question as the full pool.

\paragraph{Rotation-averaged evaluation.}
\label{sec:eval-protocol}
For each held-out question, we generate three responses under each of four cyclic option rotations, so each question's correct answer occupies every letter exactly once. Following MMBench's cyclic-permutation strategy \citep{liu2024mmbench}, we control answer-position effects, but average correctness rather than require every permutation to be answered correctly. Our metric, rotation-averaged accuracy, averages correctness over the four rotations and the three responses drawn under each, so a policy that always emits one letter scores 25\% (Appendix~\ref{app:implementation}).
Responses are limited to 2,048 tokens. We extract the boxed answer, and missing or unparseable answers count as incorrect. We call an answer that ends without a boxed answer \emph{unfinished}.

\paragraph{Uncertainty and comparison scope.}
We report means and sample standard deviations across training runs. With three runs per arm these estimates are approximate. The written plan fixed the two bands and the parity comparison with RIPE. The comparisons against random selection and the analysis of unfinished answers came after the results were known (Appendices~\ref{app:implementation} and~\ref{app:cutoff}).

\begin{table*}[t]
\centering\footnotesize
\setlength{\tabcolsep}{3pt}
\begin{tabular}{lrcccc}
\toprule
Selection & Rows & Runs & DOCCI & Geometry & Unfinished \\
\midrule
Untrained Qwen & -- & -- & 37.78 & 78.70 & 16.52 \\
\midrule
Full pool (balanced) & 3,023 & 3 & $52.76 \pm 0.54$ & $84.01 \pm 1.04$ & 10.11 \\
Full pool (original key) & 3,023 & 3 & $49.33 \pm 0.59$ & $83.30 \pm 0.64$ & 11.03 \\
\midrule
Random & 1,000 & 3 & $47.37 \pm 1.11$ & $83.17 \pm 0.21$ & 11.33 \\
Static InSight & 1,000 & 3 & $46.03 \pm 0.75$ & $83.00 \pm 0.51$ & 11.63 \\
RIPE & 1,000 & 3 & $48.53 \pm 0.46$ & $84.00 \pm 0.24$ & 10.30 \\
UNRIPE & 1,000 & 3 & $48.41 \pm 1.06$ & $82.34 \pm 0.79$ & 12.68 \\
Hard (no skip) & 1,000 & 3 & $48.83 \pm 0.06$ & $83.68 \pm 0.97$ & 10.62 \\
\textbf{SkipBand-Match (Ours)} & 1,000 & 3 & $\bm{49.91 \pm 0.43}$ & $\bm{84.52 \pm 0.63}$ & 9.45 \\
\midrule
ZPD-inspired & 1,000 & 1 & 44.86 & 83.60 & 10.52 \\
UFO-RL band (ported) & 1,000 & 1 & 46.71 & 83.41 & 11.18 \\
GRESO (online; original key) & 3,023 & 1 & 49.65 & 82.68 & 12.46 \\
\bottomrule
\end{tabular}
\caption{Rotation-averaged accuracy (\%), as means $\pm$ sample standard deviations. All arms train on DOCCI perception questions; Geometry is the 691-question geometry holdout. Rows is the number of training questions. Unfinished is the mean share (\%) of geometry answers that end without a boxed answer under the 2,048-token limit and are scored incorrect. Bold marks the best 1,000-question selection per holdout. Hard (no skip) is our control with the same score at $L=0$, and original key means the answer positions as released. A single-run row should be compared with a three-run arm only through that arm's run with the same seed (Section~\ref{sec:placement}). The selectors adapted from prior work are static InSight, ZPD-inspired, the UFO-RL band and GRESO \citep{zhou2026insight,yang2026zpd,zhao2025uforl,zheng2025greso}.}
\label{tab:main}
\end{table*}

\subsection{Main Results}
\label{sec:results}

\paragraph{DOCCI holdout.}
Match reaches 49.91\% on DOCCI, 2.54 points above random selection of the same size and 3.88 above static InSight (Table~\ref{tab:main}). It has the highest mean among the 1,000-question selections. Balanced full-pool training reaches 52.76\%, exceeding Match by 2.85 points. The comparison fixed in advance was parity between Match and RIPE to within two points, and the observed difference is $+1.38$ points.

\paragraph{Geometry holdout.}
On the geometry holdout, Match achieves 84.52\%, 1.35 points above random and 0.51 above full-pool training, which scores 84.01\% (Table~\ref{tab:main}). The untrained model scores 78.70\%, so training on perception questions raises geometry accuracy by 3.6 to 5.8 points in every arm.

\paragraph{Unfinished answers.}
Geometry problems lead the model to write long derivations. Under the 2,048-token limit, 16.52\% of the untrained model's geometry answers are unfinished, against 9.45\% to 12.68\% for the trained arms (Table~\ref{tab:main}) and at most 1.4\% of any trained arm's DOCCI answers. When we re-evaluated two models with an 8,192-token limit and recorded why each answer ended, the share of answers without a boxed answer equaled the share that reached the limit to within 0.05 points (Appendix~\ref{app:cutoff}). Across the 28 geometry evaluations of trained models, accuracy and the unfinished share correlate at $r=-0.97$. Among finished answers, the untrained model is 94.28\% accurate and the trained arms between 93.35\% and 94.45\%. Models finish different sets of answers, so this figure compares different questions across arms. Match leaves the fewest answers unfinished, 9.45\% against 11.33\% for random. Under the token limit, geometry accuracy therefore differs among arms mainly through the share of answers that finish.

\begin{figure*}[t]
 \centering
 \includegraphics[width=0.8\textwidth]{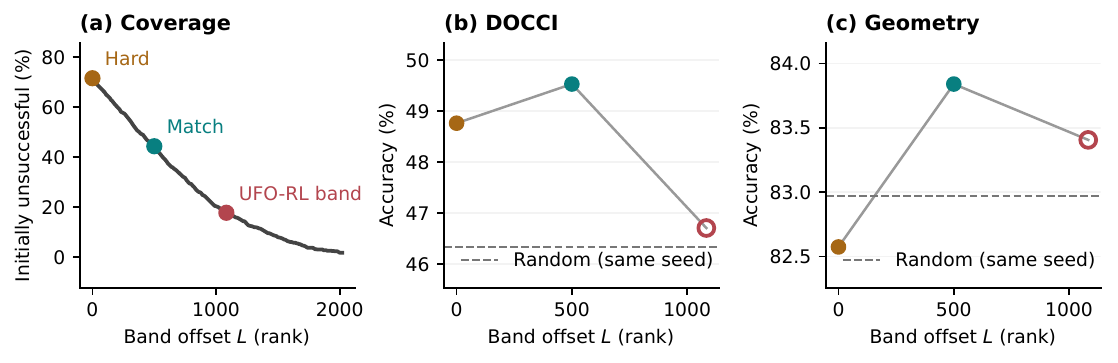}
 \caption{Where the retained band sits on the ranking. (a) Coverage, the share of retained questions that are initially unsuccessful, against band offset $L$, with the three trained bands marked. (b, c) Rotation-averaged accuracy at those offsets, all at the shared seed; the open marker is the single-run ported UFO-RL band. Lines join measured points and say nothing about offsets at which no model was trained.}
 \label{fig:retention-curve}
\end{figure*}

\paragraph{Outcome-based selectors.}
None of the four outcome-based arms (static InSight, ZPD-inspired, RIPE, and UNRIPE) is more than 1.2 points above random on either holdout. Their DOCCI differences from random's three-run mean are $-1.34$, $-2.51$ (a single run), $+1.16$, and $+1.04$ points. These results are for our static adaptations at a 1,000-question budget. GRESO reaches 49.65\% on DOCCI from the full pool in a single run, within the standard deviation of Match across its three runs, but 82.68\% on geometry. Because it trains on three times as many questions and on the original key, this comparison is between two whole training setups and does not isolate the selector.

\subsection{Placement of the Band}
\label{sec:placement}
\paragraph{Three placements under one score.}
Match and the Hard control use identical scores, selection cost, and subset size, and share 500 questions. Match is 1.08 points above Hard on DOCCI and 0.84 on geometry over three runs each (Table~\ref{tab:main}), and Appendix~\ref{app:ablations} plots the individual runs. A third band tests whether accuracy keeps rising above Match. At the seed all three share, the ported UFO-RL band reaches 46.71\% on DOCCI against 49.53\% for Match and 48.76\% for Hard, and 83.41\% on geometry against 83.84\% and 82.57\% (Figure~\ref{fig:retention-curve}b,c). Of the three placements, Match has the highest DOCCI accuracy at this seed. The 2.82-point gap to the ported band is roughly three times the 0.99-point standard deviation that run-to-run variation alone gives to a difference between two single runs (Appendix~\ref{app:implementation}), while the 0.43-point geometry gap is within the corresponding 0.98-point figure. On geometry the bands also differ in their shares of unfinished answers (Table~\ref{tab:main}). Match differs from the ported band in what it holds as much as in where it sits, since 44.3\% of its questions are initially unsuccessful, against 17.7\% of the ported band's (Figure~\ref{fig:retention-curve}a).

\paragraph{Where the differences appear.}
Splitting the DOCCI holdout into the 119 questions with no correct response in the sixteen-sample pass rates released with the data and the other 218 locates the differences (Appendix~\ref{app:strata}; Appendix~\ref{app:curves} gives a training-time counterpart). The Hard control exceeds Match by 5.3 points on the 119 but falls 4.6 points below it on the 218, and because the first group is 35.3\% of the holdout, Match stays ahead overall. Static InSight retains no initially unsuccessful training questions at this budget.

\paragraph{Likelihood among initially unsuccessful questions.}
RIPE and UNRIPE differ by 0.12 points on DOCCI despite their deliberately different halves of the initially unsuccessful questions, and by 1.66 points on geometry, where UNRIPE also leaves 2.4 points more answers unfinished (Table~\ref{tab:main}). Both subsets have 46.7\% coverage. A separate pilot experiment, which tested whether the score predicts later success on such questions, also finds no selection advantage (Appendix~\ref{app:pilot}).

\paragraph{Selection cost.}
The probe requires 48,368 responses, equal to 21.5\% of the 225,280 responses that one training run is set to generate, whereas Match, Hard and the ported band score each candidate in a single forward pass and generate nothing (Appendix~\ref{app:cost}). Choosing the offset of Match used the probe once, on this pool.

\section{Applying the Rule to a Geometry Pool}
\label{sec:geometry-pool}

The main study uses geometry only for evaluation. We also applied the rule directly to a \emph{geometry pool}, 5,808 multiple-choice geometry questions over Geo170K diagrams. The pool is disjoint from the geometry holdout by question identifier, although 362 holdout questions share a diagram with it. We balanced its answer positions, scored it with the same prefix, kept the same rank interval, ranks 500 to 1,499, which on this larger pool spans the 8.6th to 25.8th percentiles, and trained with the same recipe. Table~\ref{tab:geometry-pool} lists the completed arms on this pool that have a counterpart in Table~\ref{tab:main}. Each arm has one training run. These runs use a different setup from the main study. They were trained on four H200 GPUs and evaluated with an 8,192-token limit, under which at most 0.1\% of a trained arm's answers are unfinished, so their accuracies are not comparable with Table~\ref{tab:main} (Appendix~\ref{app:geometry-pool}).

\begin{table}[t]
\centering\footnotesize
\begin{tabular}{lrc}
\toprule
Selection from the geometry pool & Rows & Geometry \\
\midrule
Untrained Qwen & -- & 89.41 \\
\midrule
Full pool & 5,808 & 93.49 \\
Random & 1,000 & 91.76 \\
Static InSight & 1,000 & 93.23 \\
UFO-RL band (ported) & 1,000 & 92.33 \\
SkipBand-Match rule & 1,000 & 92.74 \\
\bottomrule
\end{tabular}
\caption{Rotation-averaged accuracy (\%) on the geometry holdout after training on selections from the geometry pool. The rule keeps ranks 500 to 1,499 and the ported band ranks 2,021 to 3,020. One training run per arm, evaluated with an 8,192-token limit; not comparable with Table~\ref{tab:main}.}
\label{tab:geometry-pool}
\end{table}

On the geometry holdout the rule scores 92.7\%, against 91.8\% for random selection, 92.3\% for the mean-centered band, 93.2\% for static InSight and 93.5\% for the full pool, and a second, overlapping band that starts at the pool's tenth percentile, ranks 581 to 1,580, scores 92.5\%. The rule is 0.98 points above random selection and within half a point of the other two bands. Static InSight, which samples sixteen responses per question, and the full pool are 1.47 and 1.72 points above random (Appendix~\ref{app:geometry-pool}).

One measurement suggests why skipping the lowest-scoring questions matters less on this pool. On DOCCI the ranking has a too-hard tail. In the sixteen-sample probe, 2\% of the responses to the tenth of the DOCCI pool that the model is least confident on are correct, and the rule skips that tenth entirely. On the geometry pool 67\% of the responses to the corresponding tenth are correct, and the likelihood ranking follows the probe's success rate far less closely, with a Spearman correlation of 0.25 against 0.79 on DOCCI. The geometry probe ran under the 2,048-token limit and 19.7\% of its responses were unfinished, so most of its failures are unfinished answers rather than wrong ones. The geometry pool therefore has no too-hard tail for the rule to skip. We report this as an observation from two pools, with one run per arm on the second.

\section{Related Work}
\label{sec:related-work}
Selectors for RLVR differ in what they need to rank questions, namely sampled responses, information gathered during training, or the initial model's likelihood of the correct answer.

\paragraph{Sampled responses and training signals.}
LILO prioritizes questions the model solves sometimes but not always, which it finds by sampling a few responses per candidate at every training step \citep{foster2025frontier}. InSight scores questions by a weighted mutual information over Bayesian estimates of their success rates, updated from the responses generated during training \citep{zhou2026insight}, and our static InSight arm applies its score once, before training. DEPO filters out questions with low exploration potential during training after an offline selection \citep{tang2025depo}, DAPO's dynamic sampling discards questions whose sampled responses are all right or all wrong \citep{yu2025dapo}, and GRESO predicts such questions from reward dynamics and skips them before their responses are generated \citep{zheng2025greso}. ZPD Detector, a selector for supervised fine-tuning, matches sample difficulty to a model ability estimated with item response theory and needs one generated answer per sample \citep{yang2026zpd}.

\paragraph{Likelihood scores and band selection.}
Dataset Cartography maps examples by the mean and variability of the model's likelihood of the correct label across training epochs, which requires those epochs \citep{swayamdipta2020cartography}. UFO-RL is the closest work. It scores each question in one forward pass before training, and its released code reads the likelihood of the reference answer and generates no response. It then keeps the tenth of the pool whose likelihood lies nearest the pool mean, on the principle that questions of intermediate difficulty train best \citep{zhao2025uforl}. For single-letter answers the score computed by its released code reduces to ours up to the prompt, so what distinguishes \textsc{SkipBand} is the retention rule. \textsc{SkipBand} keeps a band at a fixed rank offset above the lowest-scoring tail, whereas UFO-RL keeps a band around the pool mean. Moderate Coreset keeps examples whose scores lie near the median and notes that the best interval changes from one setting to another \citep{xia2023moderate}. Our contribution is a comparison of placements on the DOCCI pool with the score and subset size held fixed, in which the offset band is ahead of the mean-centered band in a single run (Section~\ref{sec:placement}), and Section~\ref{sec:geometry-pool} reports that on a geometry pool the same offset is within half a point of the mean-centered band.

\paragraph{Changing the learning signal.}
RL-ZVP also learns from questions whose responses all receive the same reward, which GRPO otherwise ignores \citep{le2026rlzvp}, and DIVA-GRPO draws variants of each problem at a difficulty suited to the model \citep{gao2026diva}. Neither chooses which questions of a pool to train on. \citet{wu2026seeing} train with GRPO in stages, first on perception questions and then on reasoning problems, and we use their first-stage questions to study which questions of a pool to train on.

\section{Limitations}
\label{sec:limitations}
The study covers one model, Qwen3-VL-8B-Instruct, and its effects are small. The geometry column of Table~\ref{tab:main} was measured under the 2,048-token limit, and only two models were re-evaluated under the longer limit, so differences among arms on the geometry holdout include differences in how many answers finish within the limit. We set the offset with the sixteen-sample probe on one pool, and we have no rule yet for placing the band on a new pool. On the one other pool we tried, with one training run per arm, the same offset scored within half a point of the other bands. The comparison with the mean-centered band of UFO-RL rests on one training run and on our scoring prompt. At the matched step budget a subset saves no training computation, and training on the full pool, which needs no selection, is more accurate on DOCCI and highest on the geometry pool. Appendix~\ref{app:scope} lists further limits and the comparisons we did not run.

\section{Conclusion}
\label{sec:conclusion}
In reinforcement learning with verifiable rewards, a vision-language model learns most from questions it gets right only some of the time, so which questions enter training matters. The challenge is to find them cheaply. Estimating each question's difficulty from sampled answers means generating responses to the whole pool before training begins, and ranking the pool by the likelihood the model gives each correct answer, as UFO-RL does, removes that cost with one forward pass per question. We asked which part of such a likelihood ranking a vision-language model should train on. We presented \textsc{SkipBand}, which skips the questions the model is least confident on and trains on the band that comes next, questions that are hard for the model but not too hard. Applying the rule requires no sampled answers, whereas the outcome-based selectors we compared sample sixteen answers to every question before training. Trained on the 1,000 perception questions it selects, Qwen3-VL-8B-Instruct reached 49.9\% on the DOCCI holdout and 84.5\% on the geometry holdout across three runs, the highest mean accuracy among the selections of the same size on both. With the score and the subset size held fixed, the band was 1.08 points above the lowest-scoring band on DOCCI and, in a single run, 2.82 points above a band of the same size around the pool mean, as in UFO-RL. Applied unchanged to a pool of 5,808 geometry questions, the rule scored 0.98 points above random selection.

These results suggest that the middle of a likelihood ranking is not always the best place to train, and that the questions just above the hardest ones can serve better. Next, we will test the rule on other models and on pools where the model starts lower, with several runs per selection, and study how to place the band on a new pool.

\bibliography{references}

\appendix
\section{Implementation and Reporting Details}
\label{app:implementation}

\paragraph{Scoring prefix.}
The exact assistant text appended after the model's chat template is {\small\verb|<think>I have examined the image.</think>|} followed directly by {\small\verb|\boxed{|}, with one literal backslash before \texttt{boxed}. The prefix is supplied, not generated, and contains no correct answer. Its wording is a measurement choice. The instruction at the end of the user's message asks for reasoning tags followed by a boxed answer. Its instruction names \texttt{<think>} while its example uses \texttt{<thinking>}; our format verifier accepts either matched pair. Accepting either pair is a change we made, and it applies to every training arm. The score computation checks option-token identity in the prefix context and uses the initial model as the scoring checkpoint.

\paragraph{Decomposition of the score.}
The normalization in Equation~\ref{eq:skipband-logits} spans the full vocabulary. To clarify its meaning, define the total option-token mass $m_i$ and the conditional probability among option letters $\widetilde p_i$:
\begin{equation}
\begin{split}
 m_i&=\sum_{a\in\mathcal A}\pi_{\theta_0}(t(a)\mid h(x_i)\mathbin{\Vert}c),\\
 \widetilde p_i&=\frac{\pi_{\theta_0}(t(a_i^\star)\mid h(x_i)\mathbin{\Vert}c)}{m_i}.
\end{split}
 \label{eq:option-mass}
\end{equation}
Thus $s_i=\log m_i+\log\widetilde p_i$, so the score reflects both relative answer preference and the probability of emitting an option token.

\paragraph{Rotation validation and cached evaluation.}
Balancing orders candidates by a stable hash of their original question text and assigns target letters A to D round-robin, so letter counts differ by at most one; each candidate then receives the cyclic rotation that moves its correct option to its assigned letter.
With $M$ items the rotation-averaged estimator is
\begin{equation}
 \widehat{\mathrm{Acc}}=\frac{1}{12M}
 \sum_{i=1}^{M}\sum_{k=0}^{3}\sum_{r=1}^{3}
 \mathbf{1}[\hat a_{ikr}=a_{ik}^\star].
 \label{eq:rotation-accuracy}
\end{equation}
Non-identity rotations require exactly four consecutive option lines; malformed blocks raise an error in the rotation operator. The identity rotation returns the original prompt unchanged, allowing reuse of compatible cached responses. Evaluation records per-rotation accuracies as well as their aggregate. Under rotation averaging, a policy that always emits one letter scores exactly 25\%. The code that builds the training pool keeps a question whose options it cannot read and issues a warning, whereas the evaluation code stops with an error in the same case.

\paragraph{Image and training settings.}
Images are converted to RGB and resized when necessary to lie between 262,144 and 4,194,304 pixels before model processing. Training is fully sharded, with actor update/experience microbatches of 8/32 per device, maximum gradient norm 1.0, and no warmup. Rollout sampling uses temperature 1.0 and top-$p$ 1.0, with prompt and response limits of 4,096 and 2,048 tokens; evaluation uses temperature 0.6, top-$p$ 0.95 and a 2,048-token limit. Rotation $k$ moves option text at position $j$ to $(j+k)\bmod4$ and remaps the gold letter with it. The balanced pool holds 756, 756, 756 and 755 gold answers at positions A to D. All selections are evaluated at the fixed training-step budget, without validation-based checkpoint selection.

\paragraph{Choice of retention offset.}
\label{app:offset}
We fixed the offset $L$ of \textsc{SkipBand-Match} in a written plan before we built or trained either band, at ranks 500 to 1,500, so that the retained band would have coverage comparable to RIPE. Before answer positions were balanced, coverage was 49.6\% for the band and 53.4\% for RIPE. The bands were then built on the balanced pool, where RIPE has 46.7\%. Coverage falls monotonically with the offset, and among offsets spaced 250 ranks apart $L=500$ is the nearest to that value.
\begin{center}\scriptsize
\setlength{\tabcolsep}{2.5pt}
\begin{tabular}{lrrrrrrrr}
\toprule
Offset $L$ & 0 & 250 & \textbf{500} & 750 & 1{,}000 & 1{,}250 & 1{,}500 & 2{,}000\\
Unsuccessful (\%) & 71.5 & 57.6 & \textbf{44.3} & 31.6 & 20.3 & 13.2 & 7.9 & 1.7\\
\bottomrule
\end{tabular}
\end{center}
The exact coverage match lies near $L=450$ at 46.5\%, and the offset in the plan is the round value 500. The script that builds the bands ranks on $s_i$ alone, and coverage is computed afterwards. We wrote the plan after exploratory analyses of earlier runs. For this band it predicted accuracy within two points of RIPE, and the observed difference is $+1.38$ points on DOCCI. The comparisons against random selection were not part of that plan.

\paragraph{Interpretation of seeds.}
The main runs vary data order and reuse a fixed subset per arm. We could not verify which random seeds controlled response generation in these runs. The reported spread therefore describes the available runs and does not cover independently varied generation seeds or independently redrawn subsets. We report the variation across runs as a sample standard deviation with the $n-1$ denominator. Table~\ref{tab:main} gives it for each arm, and pooling the variances of the eight three-run arms gives $0.70$ in distribution and $0.69$ on geometry. Section~\ref{sec:placement} compares two single runs rather than two arm means, so the figure it quotes there is $\sqrt{2}$ times the pooled one, $0.99$ and $0.98$. The single-run arm contributes no variance estimate of its own, and its deviation is carried over from the three-run arms.

\paragraph{Step budget and data reuse.}
At 176 batches of 256 questions, each static arm receives 45,056 question presentations. This corresponds nominally to 45.1 presentations per retained example for a 1,000-example subset and 14.9 for the full pool, with actual per-example counts determined by shuffling and batch construction. A subset of 33.1\% of the pool therefore uses the same training computation as the full pool. When the cluster interrupts a run and the run restarts, some work is repeated, and one full-pool run recorded 253,440 generated responses against the planned 225,280. We count such repeats separately from the number of responses a method is set to generate. Measured wall-clock time agrees with the matched-budget design. The completed static arms take $3.95$ to $4.30$ hours per run irrespective of subset size, of which $1.02$ to $1.17$ hours are rollout, while GRESO takes at least $5.16$ hours with $2.21$ hours of rollout, because it keeps generating until each batch holds enough questions with mixed rewards. Runs that resumed after an interruption report lower bounds.

\paragraph{Baseline reproducibility.}
Static InSight uses $\alpha_i=1+k_i$, $\beta_i=1+16-k_i$, where $k_i$ is the initial number of successes, and ranks
\begin{gather*}
\bar\phi_i(1-\bar\phi_i)\exp[-3(\bar\phi_i-0.3)^2]\,
I(R_{1:5};\Phi_i),\\
\bar\phi_i=\frac{\alpha_i}{\alpha_i+\beta_i}.
\end{gather*}
The posterior smoothing gives initially unsuccessful questions nonzero scores, and they are left out at this budget because they rank lower. Our ZPD-inspired control uses $b_i=4(d_i-d_{\min})/(d_{\max}-d_{\min})-2$ for $d_i=-s_i$, fits $\theta$ using $\mathbf{1}[\hat p_i\geq0.5]$ for the initial probe pass rate $\hat p_i$, and ranks $p_i(1-p_i)$ for $p_i=\operatorname{sigmoid}(\theta-b_i)$. All fitting uses the candidate pool. This omits the published error-aware calibration stage. The ported UFO-RL band keeps the candidates maximizing $1-(c_i-\mu)^2$, where $c_i$ is the exponential of UFO-RL's confidence, the mean log-probability of the answer tokens, and $\mu$ is its pool mean, that is, the candidates nearest the mean. Our answers are a single option letter, so the token-averaged confidence that the released UFO-RL code computes on the reference answer reduces to the score of Section~\ref{sec:skipband-score} up to the prompt; since $\exp$ is monotone the rule again selects a contiguous band, ranks $[1083,2083)$ here. The UFO-RL paper describes the scored sequence as a generated answer, and we follow the released code, which scores the reference answer in one forward pass. We retain 1,000 rather than their 10\% so that subset size matches the other arms. RIPE and UNRIPE split the 935 questions with zero correct responses in 16 attempts, taking the highest- and lowest-scoring 467 respectively, which leaves the median question in neither, over an identical 533-question core selected by static InSight score.

\section{Reward, Advantage and Policy Update}
\label{app:grpo-objective}
For a selected question $x_i$, the rollout policy $\pi_{\theta_{\mathrm{old}}}$ generates $G=5$ responses
$y_{i,1},\ldots,y_{i,G}$ under the normal reasoning prompt, without the scoring prefix.
Let $C(y,a^\star)$ indicate a correct extracted answer and $F(y)$ valid reasoning-tag and
boxed-answer formatting. The recipe's outcome reward and group-relative advantage are
\begin{align}
 r_{i,g} &=0.9\,C(y_{i,g},a_i^\star)+0.1\,F(y_{i,g}),
 \label{eq:outcome-reward}\\
 \overline r_i &=\frac1G\sum_{g=1}^G r_{i,g},\nonumber\\
 \widehat\sigma_i&=\sqrt{\tfrac{1}{G-1}\sum_{g=1}^G(r_{i,g}-\overline r_i)^2},\nonumber\\
 A_{i,g}&=\frac{r_{i,g}-\overline r_i}{\widehat\sigma_i+10^{-6}}.
 \label{eq:group-advantage}
\end{align}
The format verifier accepts either reasoning-tag spelling present in the prompt, requiring
matching opening and closing tags. This shared modification applies to every arm; correctness
scoring is unchanged. The same response-level advantage applies to every valid response token. For the sampled
token at position $t$ of response $g$, the policy ratio is
\begin{equation}
 \rho_{i,g,t}(\theta)=
 \frac{\pi_\theta(y_{i,g,t}\mid h(x_i),y_{i,g,<t})}
      {\pi_{\theta_{\mathrm{old}}}(y_{i,g,t}\mid h(x_i),y_{i,g,<t})}.
 \label{eq:policy-ratio}
\end{equation}
We retain the recipe's clipped GRPO objective \citep{shao2024deepseekmath}; writing its
tokenwise policy term as $\psi$ and the sampled reference-policy penalty as $\widehat k$,
the maximized minibatch surrogate is
\begin{equation}
 \widehat J(\theta)=
 \frac{\sum_{i,g,t}M_{i,g,t}[\psi(\rho_{i,g,t},A_{i,g})-\beta\,\widehat
 k_{i,g,t}]}{\sum_{i,g,t}M_{i,g,t}},
 \label{eq:grpo-objective}
\end{equation}
where $\beta=0.01$, $\rho$ and $\widehat k$ are evaluated at $\theta$, and $M$ masks padding and tokens beyond the response.
The objective retains asymmetric ratio clipping and the negative-advantage dual clip of the shared training recipe. Define
\begin{align}
 b(\rho,A)&=\min\{\rho A,\operatorname{clip}(\rho,0.8,1.3)A\},\\
 \psi(\rho,A)&=\begin{cases}
 b(\rho,A),&A\geq0,\\
 \max\{b(\rho,A),3A\},&A<0.
 \end{cases}
\end{align}
For numerical stability, the implementation clips the log policy ratio to $[-20,20]$ before exponentiating the unclipped branch. The group standard deviation uses the sample normalization $G-1$, which follows the implementation, since the original description writes the standard deviation without stating the normalization \citep{shao2024deepseekmath}. Advantages and old-policy probabilities are held fixed during each actor update, and policy and reference penalties are averaged over valid response tokens, rather than averaging per-response means.

For the sampled token at context $u_{i,g,t}=(h(x_i),y_{i,g,<t})$, the reference penalty is
\begin{equation}
 \begin{split}
 d_{i,g,t}&=\operatorname{clip}\!\left(
 \log\frac{\pi_{\mathrm{ref}}(y_{i,g,t}\mid u_{i,g,t})}
 {\pi_\theta(y_{i,g,t}\mid u_{i,g,t})},-20,20\right),\\
 \widehat k_{i,g,t}&=\operatorname{clip}\!\left(
 \exp(d_{i,g,t})-d_{i,g,t}-1,-10,10\right).
 \end{split}
\end{equation}
This sampled penalty is added to the actor loss with coefficient $0.01$; it is not subtracted from the verifier reward before group normalization. It is a sampled estimate of the reference-policy penalty on each observed token, in place of a divergence summed over the vocabulary. The actor minimizes $-\widehat J$ using AdamW. Neither the correct-answer score nor the selection rank appears in this loss.

\paragraph{Zero group advantage.}
When every response in a group receives the same total reward, Equation~\ref{eq:group-advantage} gives zero reward advantage. The reference-policy term can still have a gradient, and a question unsolved by the probe can become informative later in training (Appendix~\ref{app:curves}).

\section{Selection-Signal Requirements}
\label{app:cost}
\begin{table}[t]
\centering\small
\scriptsize
\begin{tabular}{lrr}
\toprule
Selection & Forward passes & Responses \\
\midrule
Full pool / Random & 0 & 0 \\
SkipBand-Match (Ours) / Hard (no skip) & 3,023 & 0 \\
UFO-RL band (ported) & 3,023 & 0 \\
Static InSight & 0 & 48,368 \\
RIPE / UNRIPE & 3,023 & 48,368 \\
ZPD-inspired & 3,023 & 48,368 \\
GRESO (no offline probe) & 0 & 0 \\
\bottomrule
\end{tabular}
\caption{What each arm needs before training to choose its subset. Forward passes and generated responses (Responses) are distinct units, and the first column counts passes beyond those that generation already performs. The ported band entry is the cost of the arm we ran. The published method likewise reports one forward pass per candidate, and its released code generates no responses. The selectors adapted from prior work are static InSight, ZPD-inspired, the UFO-RL band and GRESO \citep{zhou2026insight,yang2026zpd,zhao2025uforl,zheng2025greso}.}
\label{tab:cost}
\end{table}
Table~\ref{tab:cost} reports what each arm needs for selection, separately from training. Static InSight alone pays the 16-attempt probe without also computing correct-answer scores.
Every completed static arm has the same planned training budget, so a smaller subset uses the same training computation (Appendix~\ref{app:implementation}). We report operation counts. What the evidence supports is that \textsc{SkipBand} needs no generation when it is applied, unlike the probe-based controls we evaluated, and we report the measured accuracy alongside. Choosing the offset of \textsc{SkipBand-Match} used the probe once, on the DOCCI pool.

\section{Unfinished Answers on the Geometry Holdout}
\label{app:cutoff}
Table~\ref{tab:cutoff} gives, for every trained arm, the share of geometry answers that end without a boxed answer and the accuracy among the answers that have one. Both are computed from the stored evaluation records of the runs behind Table~\ref{tab:main}, which hold the share of answers without a boxed answer for every evaluation.

\begin{table}[t]
\centering\footnotesize
\setlength{\tabcolsep}{4pt}
\begin{tabular}{lcccc}
\toprule
Selection & Runs & All & Unfinished & Finished \\
\midrule
Untrained Qwen & -- & 78.70 & 16.52 & 94.28 \\
\midrule
Full pool (balanced) & 3 & 84.01 & 10.11 & 93.47 \\
Full pool (original key) & 3 & 83.30 & 11.03 & 93.62 \\
Random & 3 & 83.17 & 11.33 & 93.80 \\
Static InSight & 3 & 83.00 & 11.63 & 93.93 \\
RIPE & 3 & 84.00 & 10.30 & 93.65 \\
UNRIPE & 3 & 82.34 & 12.68 & 94.30 \\
Hard (no skip) & 3 & 83.68 & 10.62 & 93.62 \\
SkipBand-Match (Ours) & 3 & 84.52 & 9.45 & 93.35 \\
\midrule
ZPD-inspired & 1 & 83.60 & 10.52 & 93.43 \\
UFO-RL band (ported) & 1 & 83.41 & 11.18 & 93.90 \\
GRESO & 1 & 82.68 & 12.46 & 94.45 \\
LIMR-inspired & 1 & 83.83 & 10.89 & 94.07 \\
\bottomrule
\end{tabular}
\caption{Geometry holdout under the 2,048-token limit, as means over runs. All is rotation-averaged accuracy (\%) with unfinished answers counted as incorrect, as in Table~\ref{tab:main}. Unfinished is the share of answers (\%) without a boxed answer. Finished is accuracy (\%) among answers with a boxed answer.}
\label{tab:cutoff}
\end{table}

The evaluations behind Table~\ref{tab:main} did not record why an answer ended. We later re-evaluated two models, the untrained model and one Match checkpoint, on the geometry holdout with an 8,192-token limit, and recorded why each answer ended. For both, the share of answers without a boxed answer and the share that reached the token limit agree to within 0.05 points (3.51\% and 3.56\% for the untrained model, 1.64\% and 1.65\% for the checkpoint), and accuracy rises from 78.70\% to 89.41\% and from 83.84\% to 90.46\%. We therefore read an unfinished answer under the 2,048-token limit as an answer cut off by the limit. This reading is direct for those two models at the 8,192-token limit, and inferred at the 2,048-token limit and for the other models.

Among finished answers, Match's three runs score 93.43\%, 92.99\% and 93.63\% and random's score 93.73\%, 94.11\% and 93.54\%, a difference in means of $-0.45$ points before rounding. The unfinished shares differ by $-1.88$ points. Across the 28 geometry evaluations of trained models, accuracy and the unfinished share have a Pearson correlation of $-0.97$. Models finish different sets of answers, so accuracy among finished answers compares different questions and does not rank the arms. On DOCCI, 2.9\% of the untrained model's answers and at most 1.4\% of a trained arm's are unfinished. The untrained model's geometry accuracy was measured after the trained arms', on different hardware, with the same script, data and sampling settings. We made this analysis after the results of Table~\ref{tab:main} were known.

\section{Geometry-Pool Runs}
\label{app:geometry-pool}
The geometry pool holds 5,808 four-option questions from the same Geo170K-derived source as the geometry holdout, disjoint from it by question identifier, and its answer positions are balanced so that each letter is correct for 1,452 questions. Every arm trains Qwen3-VL-8B-Instruct for 176 steps with the recipe of the main study, on four H200 GPUs instead of eight B200 GPUs, with one training run per arm. The rule keeps ranks 500 to 1,499 of the pool's ranking by $s_i$, the 8.6th to 25.8th percentiles, and the ported mean-centered rule of Appendix~\ref{app:implementation} keeps ranks 2,021 to 3,020. We did not train the Hard control on this pool. Static InSight samples 16 answers for each question, 92,928 in total. The geometry holdout is the 691 questions of the main study, and 362 of them share a diagram with the geometry pool.

Evaluation follows the rotation-averaged protocol with one change, a limit of 8,192 tokens instead of 2,048. The scoring script also accepts an answer that boxes the value of exactly one option, and no answer in these evaluations needed that rule. Under this limit the untrained model scores 89.41\% with 3.56\% of its answers cut off, and no trained arm has more than 0.10\% cut off.

The rule's differences from the other arms trained on the geometry pool are $+0.98$ points against random selection, $+0.41$ against the ported UFO-RL band, $+0.24$ against the band at ranks 581 to 1,580, $-0.49$ against static InSight and $-0.75$ against the full pool. Against random selection, static InSight gains 1.47 points and the full pool 1.72 points (differences are computed before rounding).

By tenth of the likelihood ranking, from the least confident, the untrained model's mean success rate over sixteen sampled responses is 67, 68, 67, 70, 74, 77, 81, 80, 87 and 95\% on the geometry pool, and 2, 5, 11, 18, 26, 38, 50, 66, 83 and 94\% on the DOCCI pool. The Spearman correlation between score and success rate is 0.25 over the 5,808 geometry questions and 0.79 over the 3,023 DOCCI questions. Both probes ran under the 2,048-token limit. In the geometry probe 19.7\% of the responses were unfinished, which is about 85\% of its failures, so its success rate mostly reflects whether an answer finished. These runs and analyses were made after the main study and are reported as a description of one further pool, with a setup that differs from the main study in hardware and evaluation limit.

\section{Accuracy by Initial Probe Outcome}
\label{app:strata}
The DOCCI holdout contains 119 questions with no correct response in the sixteen-response pass rates released with the questions \citep{wu2026seeing}, which we call the original probe, and 218 with at least one. Table~\ref{tab:slices} splits accuracy by this outcome and reports each training set's coverage, computed from our probe of the balanced pool. These probes use different option orientations, so coverage and held-out strata are defined separately. All trained rows use the same three runs as Table~\ref{tab:main}; their overall accuracies reproduce that table.

\begin{table}[t]
\centering\small
\scriptsize
\setlength{\tabcolsep}{4pt}
\begin{tabular}{lcrrrr}
\toprule
Arm & Runs & Coverage & Overall & Unsuccessful & Other \\
 & & & & (119) & (218) \\
\midrule
Static InSight & 3 & 0.0\% & 46.03 & 17.13 & 61.80 \\
Random & 3 & 30.6\% & 47.37 & 19.70 & 62.47 \\
Balanced full pool & 3 & 30.9\% & 52.76 & 27.05 & 66.79 \\
SkipBand-Match & 3 & 44.3\% & 49.91 & 27.82 & 61.96 \\
RIPE & 3 & 46.7\% & 48.53 & 21.34 & 63.38 \\
UNRIPE & 3 & 46.7\% & 48.41 & 20.12 & 63.85 \\
Hard (no skip) & 3 & 71.5\% & 48.83 & 33.12 & 57.40 \\
Untrained Qwen & -- & -- & 37.78 & 10.36 & 52.75 \\
\bottomrule
\end{tabular}
\caption{Rotation-averaged accuracy (\%) by initial held-out probe outcome, averaged over the three training runs of Table~\ref{tab:main}. Unsuccessful denotes zero successes in the original 16-attempt probe; other denotes at least one success. Coverage uses the balanced training-pool probe. The untrained reference is a single checkpoint.}
\label{tab:slices}
\end{table}

The slices locate three differences hidden by aggregate accuracy. First, the Hard control exceeds Match by 5.3 points on initially unsuccessful questions but falls 4.6 points below it on the other questions. Because the unsuccessful stratum accounts for 35.3\% of the holdout, the latter difference outweighs the former, leaving Match ahead overall. Second, static InSight retains no initially unsuccessful training questions at this budget; its deficit relative to Match is 10.7 points on the unsuccessful holdout stratum, compared with 3.9 points overall. Third, balanced full-pool training is numerically close to Match on the unsuccessful stratum (27.05\% versus 27.82\%), but scores higher on the other questions (66.79\% versus 61.96\%), accounting for its higher aggregate accuracy.

Arms differ in question identity and, for the full-pool reference, subset size. Even the nearly coverage-matched Match and RIPE selections differ on both groups.

\section{Training Dynamics by Initial Difficulty}
\label{app:curves}
Table~\ref{tab:slices} splits the \emph{holdout} by initial probe outcome. Table~\ref{tab:curves} reports the training-time counterpart over the candidate pool, refining that table's \emph{other} column into questions the probe solved sometimes and questions it always solved. The source is the response log of a single full-pool run under the original answer key, with 140{,}800 records over the 110 steps recorded before the run was interrupted.

\begin{table}[t]
\centering\small
\scriptsize
\setlength{\tabcolsep}{5pt}
\begin{tabular}{lrrr}
\toprule
Steps & Unsuccessful & Partial & Always solved \\
\midrule
1--10 & 0.053 & 0.483 & 0.934 \\
11--20 & 0.066 & 0.532 & 0.948 \\
21--30 & 0.096 & 0.563 & 0.965 \\
31--40 & 0.126 & 0.628 & 0.969 \\
41--50 & 0.158 & 0.655 & 0.976 \\
51--60 & 0.198 & 0.698 & 0.974 \\
61--70 & 0.229 & 0.734 & 0.984 \\
71--80 & 0.275 & 0.752 & 0.975 \\
81--90 & 0.295 & 0.787 & 0.987 \\
91--100 & 0.337 & 0.798 & 0.980 \\
101--110 & 0.364 & 0.817 & 0.987 \\
\midrule
Change & $+0.311$ & $+0.334$ & $+0.053$ \\
\bottomrule
\end{tabular}
\caption{Training accuracy on the candidate pool by initial probe outcome, in ten-step bins, from one full-pool run under the original answer key. Unsuccessful denotes zero successes in the 16-attempt probe, always solved denotes sixteen, and partial the remainder.}
\label{tab:curves}
\end{table}

The two moving strata gain comparable amounts, while the always-solved stratum has almost no headroom left. They also start moving at different times. Measured against its own first bin, the partial group exceeds $+0.02$ at steps 11 to 20 and the unsuccessful group only at steps 21 to 30. This is consistent with the two ends of the ranking being weak for different reasons, a lowest-score band holding many questions that begin near zero and move late, and a band near the pool mean holding many that are already close to ceiling. The run also shows that questions with zero successes in a finite probe begin to receive differing rewards as training proceeds, which is the observation Appendix~\ref{app:scope} relies on.

\section{Per-Run Selection Ablations}
\label{app:ablations}
\begin{figure*}[t]
 \centering
 \includegraphics[width=0.8\textwidth]{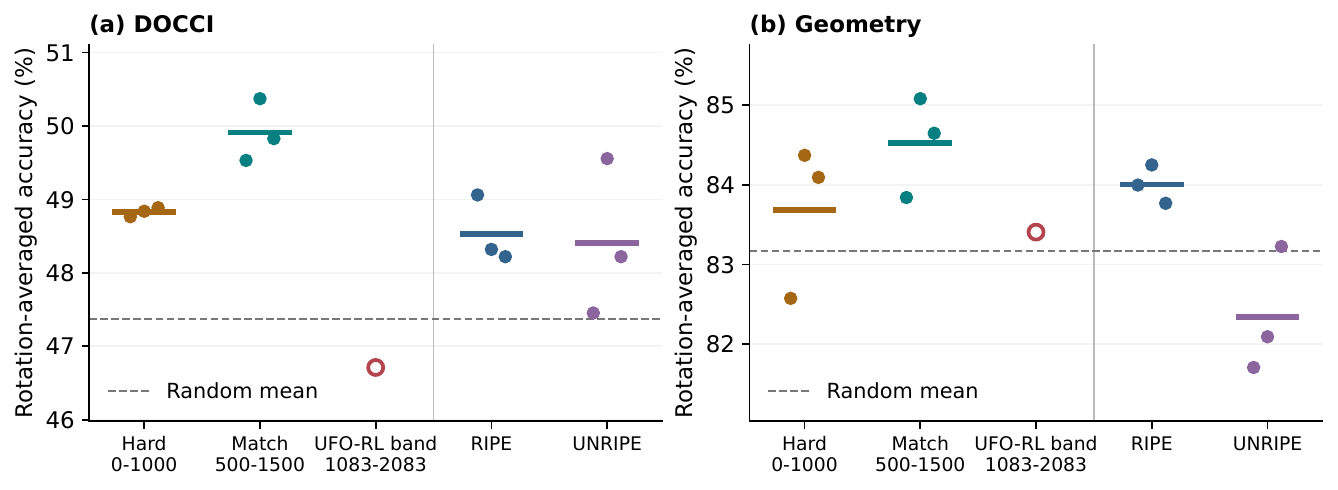}
 \caption{Selection ablations across individual training runs. Dots are run accuracies, segments their means, and the dashed line the random-selection mean. Left of the vertical line, arms are ordered by band position; right of it, RIPE and UNRIPE differ only in the unsuccessful-question half. The open marker is the single-run ported UFO-RL band, without a mean segment. Dots are offset horizontally for visibility.}
 \label{fig:selection-ablations}
\end{figure*}

Figure~\ref{fig:selection-ablations} plots the individual training runs behind the selection comparisons in Section~\ref{sec:placement}. The arms left of the vertical line are the three bands; those right of it are RIPE and UNRIPE. Means and sample deviations for every arm appear in Table~\ref{tab:main}.

\section{Pilot Analyses: Prediction, Selection, and Answer Position}
\label{app:pilot}
These preliminary experiments use the original answer positions and the original probe, the sixteen-response pass rates released with the questions \citep{wu2026seeing}, and they precede the balanced-pool study. They informed the method's development.

\paragraph{Predicting subsequent solvability.}
Among 119 held-out questions with zero successes in the initial 16-attempt probe, we label a question as subsequently solved when a full-pool-trained model answers it correctly in at least two of three evaluation responses at the original option orientation. Initial correct-answer log probability predicts this label with an area under the ROC curve (AUC) of 0.702. The higher-scoring half has a subsequent success rate of 55.9\%, compared with 23.3\% for the lower-scoring half; the difference is 32.6 percentage points. Using a second full-pool training run to define the outcome gives AUC 0.723 on the same questions. This checks sensitivity to the training outcome, not generalization to a fresh set of questions. We had already inspected this result before we ran the initial analysis.

\paragraph{Testing selection utility.}
In the original-orientation training pool, 1,068 examples had zero initial successes. Pilot RIPE and UNRIPE selections each contain 534 of these examples and the same 466 other examples, differing only in taking the higher- or lower-likelihood half. Under rotation-averaged evaluation, their accuracies are 48.34\% and 48.32\%; the difference is 0.02 points, with one training run per selection. These pilot subsets differ from the balanced-pool controls in the main study and are kept separate from them. Thus the ability of the score to predict later success did not yield a selection advantage in this pilot.

\paragraph{Sensitivity to answer positions.}
For the pilot full-pool model, original-orientation accuracy is 64.69\%, compared with 49.58\% after rotation averaging. The corresponding values for the untrained model in that pilot evaluation are 38.38\% and 37.98\%. This difference motivated balancing the training answer positions and using rotation-averaged evaluation in the main study.

\paragraph{Answer orientation and subset composition.}
Balancing makes the candidate pool uniform in gold-letter counts, but selection can change its composition. Match's shares for letters A to D are 25.4\%, 24.1\%, 21.4\%, and 29.1\%, versus 26.0\%, 24.5\%, 24.1\%, and 25.4\% for Hard. Rotation-averaged evaluation controls the evaluation key, not the training subset's composition. An exploratory comparison of 755 questions shared by the originally oriented and balanced initially unsuccessful strata gives a Spearman score correlation of 0.8558; 565 questions undergo a non-identity option rotation. This supports recomputing scores after balancing. Original-key full-pool training scores 49.33\% on DOCCI, compared with 52.76\% for balanced full-pool training, and the two also differ in training inputs.

\paragraph{Prediction after changing the scoring orientation.}
An auxiliary analysis labels initially unsuccessful training examples by whether their mean response accuracy exceeds 20\% during training steps 91 to 110. Of 1,068 candidate examples, 1,052 have observations in this window and 445 meet the threshold. Scores at the original option positions yield AUC 0.6900; scores after answer-position balancing yield AUC 0.6639. This check uses training-pool observations and a different label from the held-out analysis above; so the two AUCs measure different things.

\section{Scope and Outstanding Tests}
\label{app:scope}
Our main study uses one DOCCI-derived selection pool, a 337-question DOCCI holdout, and one geometry holdout, all from one released source, and we did not evaluate on standard multimodal benchmarks. Three training runs per arm and single-run auxiliary arms limit statistical precision, and random selection is one drawn subset per pool. The score is defined for multiple-choice questions answered by a single option letter, and both pools have four options. Correct-letter scores may depend on answer position, prefix wording, tokenization, and answer-format probability, and the current experiments do not isolate these effects. On the DOCCI pool we trained three offsets at one width, so the sensitivity to the offset and to the width of the band is not known, and on the geometry pool we trained one neighboring band and no Hard control. We did not train the same band on the sampled success rate, a random subset with the same coverage, or a ranking from one or two samples per question, so the contribution of the score is not separated from that of the band. On DOCCI the likelihood ranking follows the sampled success rate closely, so the band may act as a low-cost stand-in for a band on the success rate. We also did not run UFO-RL with its own prompt and its tenth of the pool, or vary the rollout seeds independently. A zero-success probe result is a finite-sample observation, and such questions can receive differing rewards later in training (Appendix~\ref{app:curves}).

\section{Supplementary Trajectory-Based Comparison}
\label{app:limr}
We attribute an available 1,000-question subset to the rewards that each question received over a preceding full-pool run and describe it as LIMR-inspired \citep{li2025limr}. We have not verified its exact selection rule, so we report it here and not in Table~\ref{tab:main}. One training run obtains 47.13\% in distribution and 83.83\% on geometry, differences of $-0.24$ and $+0.66$ points from random. Its selection needs a preceding training run, 225,280 generated responses if no such run is available.

\end{document}